\pdfoutput=1
\documentclass[11pt,letterpaper]{article}

\usepackage[T1]{fontenc}
\usepackage{amsmath}
\IfFileExists{newtxtext.sty}{\usepackage{newtxtext,newtxmath}}{\usepackage{mathptmx}}
\usepackage[letterpaper,top=1in,bottom=1in,left=1in,right=1in,headheight=14pt]{geometry}
\usepackage{booktabs,graphicx,caption,subcaption,tabularx,array,multirow,xcolor,microtype,enumitem}
\usepackage{setspace}
\usepackage{titlesec}
\usepackage{fancyhdr}
\usepackage{xurl}
\usepackage[authoryear,round]{natbib}
\setcitestyle{aysep={,},yysep={,},notesep={, }}
\usepackage[hidelinks]{hyperref}
\hypersetup{
  pdftitle={What Can Machine Learning Learn About Bitcoin's Next-Day Direction?},
  pdfauthor={Wirachapong Suwanphibun, Shivesh Prakash, Xin Yang Soo},
  pdfsubject={Tuned comparison of supervised learners for Bitcoin direction forecasting},
  pdfkeywords={Bitcoin, cryptocurrency, return predictability, machine learning, model selection, walk-forward validation, change-point detection}
}

\definecolor{accent}{HTML}{1F63B5}
\definecolor{papergray}{HTML}{555555}

\setlist{itemsep=1pt,topsep=2pt}
\titleformat{\section}[hang]{\Large\bfseries}{\thesection}{0.7em}{}
\titleformat{\subsection}[hang]{\large\bfseries}{\thesubsection}{0.65em}{}
\titleformat{\paragraph}[runin]{\normalsize\bfseries}{}{0pt}{}
\titlespacing*{\section}{0pt}{2.2ex plus 0.6ex minus 0.2ex}{1.0ex}
\titlespacing*{\subsection}{0pt}{1.8ex plus 0.4ex minus 0.2ex}{0.7ex}
\titlespacing*{\paragraph}{0pt}{1.0ex plus 0.3ex minus 0.2ex}{0.6em}
\fancypagestyle{paperstyle}{%
  \fancyhf{}
  \fancyhead[L]{\footnotesize\color{papergray}Learning Bitcoin's next-day direction}
  \fancyhead[R]{\footnotesize\color{papergray}\thepage}
  
}
\AtBeginDocument{}
\newcommand{\nModels}{20}
\newcommand{\nDevRows}{34{,}198}
\newcommand{\nOosRows}{34{,}389}
\newcommand{\nTrials}{30}
\newcommand{\devSVMauc}{0.539}
\newcommand{\oosSVMauc}{0.503}
\newcommand{\devMajLL}{0.695}
\newcommand{\oosMajLL}{0.694}
\newcommand{\foldWinRidge}{28}
\newcommand{\foldWinET}{28}
\newcommand{\gateCP}{0.504}
\newcommand{\gateNoise}{0.512}
\newcommand{\gateBase}{0.509}

\makeatletter
\renewcommand{\maketitle}{%
  \thispagestyle{empty}
  \vspace*{0.25in}
  \begin{center}
    {\fontsize{20}{25}\selectfont\bfseries What Can Machine Learning Learn About\\[0.1em] Bitcoin's Next-Day Direction?\par}
    \vspace{1.3em}
    {\large Wirachapong Suwanphibun\qquad Shivesh Prakash\textsuperscript{*}\qquad Xin Yang Soo\par}
    \vspace{0.6em}
    {\normalsize University of California, Berkeley\par}
    \vspace{0.6em}
    {\normalsize December 2026\par}
  \end{center}
  \begingroup
    \renewcommand{\thefootnote}{\fnsymbol{footnote}}%
    \footnotetext[1]{Corresponding author: Shivesh Prakash, \href{mailto:shivesh_prakash@berkeley.edu}{shivesh\_prakash@berkeley.edu}
    (ORCID \href{https://orcid.org/0009-0007-4120-0921}{0009-0007-4120-0921}). Code, data and every model prediction
    behind the tables and figures: \url{https://github.com/Shivesh777/MFE230P}.}%
  \endgroup
}
\makeatother

\begin{document}
\maketitle

\begin{abstract}
\noindent We forecast the sign of Bitcoin's next-24-hour return every hour, using 25 causal price, volatility and order-flow
features from Binance spot data. We compare \nModels{} supervised learners from eight families: penalised logistic
regression, discriminant analysis, nearest neighbours, linear and kernel SVMs, a single tree, bagged and boosted
trees, multilayer perceptrons and a GRU. We also include AR, Kalman-filter, $k$-means and momentum baselines. Every
model is tuned with the same budget inside a purged quarterly walk-forward over 2019--2022 (development). The frozen
protocol is then run once on 2023--2026 (final out-of-sample). Directional skill is small and fragile. Pooled test
AUCs lie between 0.49 and 0.54, accuracy is at most 52\%, and no model beats a constant forecast in log loss. The best
development model, an RBF SVM (AUC \devSVMauc), falls to \oosSVMauc{} out of sample. Flexible learners reach in-sample
AUCs of 0.7--1.0 yet do no better than a ridge logit or a one-variable momentum rule. Diagnostics locate the problem.
Out-of-sample AUC is flat in model complexity once trees are averaged, and validation blocks are too noisy for
hyperparameter search to help. Most remaining error comes from a drifting share of up-days that no model forecasts.
A weak within-quarter ranking signal is nevertheless real: ridge and extra-trees AUCs each exceed 0.5 in
\foldWinRidge{} of 32 quarters. An expanding training window raises
out-of-sample AUC by 0.02--0.03 by fixing the level. The same features predict 1- and 4-hour direction much
better (AUC 0.54--0.56, above 0.5 in every quarter), so the learners work and the 24-hour signal is faint. Funding-rate, ETH and
open-interest data add nothing. Features from a neural change-point detector trained on simulated breaks add nothing
either, as inputs or inside a meta-labeling gate, where they perform like five columns of random noise.

\end{abstract}

\vspace{0.6em}
\begin{center}
\small
\textbf{Keywords:} Bitcoin; cryptocurrency; return predictability; machine learning; model selection; hyperparameter
tuning; walk-forward validation; change-point detection
\par\smallskip
\textbf{JEL:} C45, C52, C53, C58, G14, G17
\end{center}
\clearpage

\section{Introduction}\label{sec:intro}
Can a machine-learning model tell whether Bitcoin will be higher or lower 24 hours from now? The question is a clean
test of supervised learning in finance. The target is binary and balanced, hourly data are plentiful, and the signal
is known to be weak. Bitcoin's daily momentum is statistically significant but explains at most about one percent of
the variation in next-day returns \citep{liu2021risks}, and the best machine-learning forecasts of its direction one
to sixty minutes ahead are right 52--56\% of the time \citep{jaquart2021short}. With so little signal, differences
between models depend less on their flexibility than on how they trade bias against variance, how they are tuned and
how they cope when the data-generating process drifts. That makes it a good setting for asking \emph{why} a model wins
or loses. It also tests whether the ranking of learners found for US stocks, where regression trees and neural
networks roughly double the out-of-sample $R^2$ of a linear benchmark \citep{gu2020empirical}, carries over to a single
volatile asset at a short horizon.

This study began with a narrower question: whether a neural change-point detector, trained only on simulated series
\citep{li2024automatic} and inspired by the change-point features of \citet{wood2022slow}, could improve tree-based
forecasts directly or through a meta-labeling gate \citep{lopezdeprado2018advances}. Its development results were
mixed, and configurations selected on validation did not beat the baseline. Here we widen the scope in four ways.
First, we compare \nModels{} learners from eight families (penalised linear, generative, instance-based, SVM, single
tree, bagging, boosting and neural networks) with classical baselines (AR, a Kalman filter, $k$-means regimes and
a momentum rule), all tuned with the same budget under the same purged walk-forward protocol (Sections~\ref{sec:models}
and~\ref{sec:protocol}). Second, for every model we measure overfitting (the train--test gap), noisy tuning
(validation optimism), calibration drift, the effect of more data (learning curves) and the effect of the loss
function or kernel (Section~\ref{sec:results}). Third, we test expanding against rolling windows, monthly retraining,
funding-rate, ETH and open-interest data, and horizons from 1 hour to 1 week (Section~\ref{sec:ext}). Fourth, we froze
all choices on 2019--2022 and then ran the protocol once on 2023--2026, a period none of us had used.

The main finding is negative. No model ranks next-day direction much better than chance (pooled test AUC between 0.50
and 0.54). Flexible learners (boosting, deep MLPs, RBF SVMs) reach in-sample AUCs of 0.7--1.0, yet out of sample they
do no better than a ridge logit or a one-variable momentum rule. A weak but persistent ranking signal \emph{within}
each quarter (AUC above 0.5 in about four quarters out of five) is diluted when the quarters are pooled, because the
share of up-days moves from quarter to quarter and no model forecasts that level. Change-point features do not change
this. Table~\ref{tab:understanding} summarises each model, when to use it and what we found.

Section~\ref{sec:related} relates these results to the literature. The ranking of learners is the reverse of the one
found for US stocks. The weak results of neural networks agree with benchmarks on tabular data, and the gains from
tuning the penalty of linear models agree with studies of tunability. The faint 24-hour signal and the stronger 1-hour
signal are in line with the evidence on cryptocurrency momentum and on minute-level Bitcoin prediction. The drifting
base rate is a form of the instability that defeats equity-premium predictors, and the gain from an expanding window
is the bias--variance trade-off of estimation windows under structural breaks. Throughout, we follow the point-in-time
discipline that recent work applies to language models: nothing used to fit, tune or select a model postdates the
hour it forecasts.

\section{Related literature}\label{sec:related}

\paragraph{Machine learning and return prediction.}
For US stocks, regression trees and neural networks roughly double the monthly out-of-sample $R^2$ of a linear model
with size, value and momentum (0.33--0.40\% against 0.16\%), and the gains come from interactions among predictors
\citep{gu2020empirical}. The same study finds that networks do best with three hidden layers and attributes the
decline beyond that to a small sample and a low signal-to-noise ratio. \citet{kelly2024virtue} argue that complexity
is a virtue: in theory, ridge regressions with more parameters than observations raise the Sharpe ratio of a timing
strategy, and in monthly US market data their random-feature models have negative out-of-sample $R^2$ yet earn
significant alphas and cut exposure ahead of 14 of the 15 recessions in their test sample. \citet{kelly2023financial}
survey the field. Price paths themselves can be inputs, as when convolutional networks read images of past prices and
volume to predict stock returns \citep{jiang2023reimagining}. Other designs let factor loadings depend on
characteristics \citep{kelly2019characteristics}, estimate the stochastic discount factor with deep networks
\citep{chen2024deep} or grow test assets on panel trees \citep{cong2025ptree}. When many learners are fit to the same
data, the spread of their forecasts behaves like disagreement among investors and predicts returns
\citep{bali2023mfd}, and the predictability that machine-learning signals find is concentrated in stocks that are
hard to arbitrage and weakens under economic restrictions \citep{avramov2023machine}. Interpretable models need not
give up accuracy. For corporate bonds, a glass-box model, an explainable boosting machine whose additive shape
functions and pairwise interactions can be read directly, forecasts returns about as well as random forests and
XGBoost and shows that changes in financial and macroeconomic uncertainty carry most of the signal
\citep{bell2026glassbox,bell2024glassboxnber,bell2024glassboxssrn}. In the same study, SHAP explanations
\citep{lundberg2017unified} of the random forest and XGBoost agree with the glass-box model on main effects and
differ on interactions. AlphaGlass trains an additive portfolio rule, one shape function per characteristic, end to
end on the Sharpe ratio \citep{bell2026alphaglass,bell2026alphaglassssrn}, and an interpretable mortgage-scoring model
with a built-in fairness constraint narrows the shortfall for minority borrowers \citep{bell2025fairness}. Language
models can also stand in for people: asked to answer an investment survey, they reproduce how preferences differ with
income, gender and age, but by default answer like young, high-income investors \citep{fedyk2026ai,fedyk2024aissrn}.
Our setting is much smaller: one asset, a binary target and a daily horizon. Table~\ref{tab:understanding} does the
job that shape functions do in a glass-box model. For each learner, it states what the model fits and what our
diagnostics show.

\paragraph{Trees, neural networks and tuning on tabular data.}
Our learners are standard: random forests \citep{breiman2001random}, extremely randomised trees
\citep{geurts2006extremely}, gradient boosting \citep{friedman2001greedy} in its XGBoost, LightGBM and CatBoost
implementations \citep{chen2016xgboost,ke2017lightgbm,prokhorenkova2018catboost}, and the penalised linear,
discriminant, nearest-neighbour, kernel and neural models of \citet{hastie2009elements}. On 45 medium-sized tabular
benchmarks, with training sets capped at 10{,}000 rows and about 400 random-search iterations per model, tree
ensembles beat multilayer perceptrons, residual networks and two transformer architectures at every tuning budget
\citep{grinsztajn2022tree}. The authors trace the gap to three properties of neural networks: a bias toward overly
smooth functions, sensitivity to uninformative features and invariance to rotations of the inputs. XGBoost also beats
recent deep tabular models in \citet{shwartzziv2022tabular}, and random forests rank among the best of 179 classifiers
on 121 data sets in \citet{fernandezdelgado2014hundreds}. Tuning is a second source of differences between learners.
Across 38 binary classification data sets, SVMs and elastic nets gain most from tuning relative to good defaults, and
random forests least \citep{probst2019tunability}. Random search \citep{bergstra2012random} and tree-structured Parzen
estimators \citep{bergstra2011algorithms,akiba2019optuna} are the usual search methods. Search has its own risk.
\citet{cawley2010overfitting} show that the variance of a model-selection criterion lets the optimiser fit the noise in
it, so that the resulting optimism can be as large as the differences between learning algorithms;
\citet{varma2006bias} make the same point for cross-validated error estimates. Deep networks can also fit randomly
labelled data perfectly \citep{zhang2021understanding}, so a good training fit says little about generalisation. Our
time series shows the same patterns: tuning helps the penalised linear models and hurts boosting and MLPs
(Section~\ref{sec:tuning}), and the validation scores of the selected settings overstate test AUC by 0.05--0.07
(Section~\ref{sec:overfit}).

\paragraph{Predicting cryptocurrency returns.}
Cryptocurrency returns have little exposure to the stock, currency, commodity and macroeconomic factors that price
traditional assets. Cryptocurrency momentum and investor attention, measured by Google searches and Twitter posts,
predict them at weekly horizons. At the daily horizon, Bitcoin's momentum coefficient is statistically significant,
but the $R^2$ is at most about one percent and bootstrapped $t$-statistics are much smaller than conventional ones
\citep{liu2021risks}. A market, a size and a momentum factor capture the cross-section of cryptocurrency returns
\citep{liu2022common}. Bitcoin's early price history was informationally inefficient
\citep{urquhart2016inefficiency}, exchanges were segmented enough to leave large and recurrent arbitrage spreads
\citep{makarov2020trading}, and stablecoin issuance timed after market declines supported prices
\citep{griffin2020bitcoin}. Equilibrium models value cryptocurrencies through adoption, network effects and
transactional benefits \citep{cong2021tokenomics,sockin2023model,biais2023equilibrium}, quantities that hourly price
data do not observe. The design closest to ours is that of \citet{jaquart2021short}, who train recurrent networks,
gradient boosting, random forests and logistic regression on technical, blockchain, sentiment and cross-asset features
to forecast Bitcoin's direction 1 to 60 minutes ahead. Their accuracy rises with the horizon, from 51.9\% to 56.0\%
for the best model, and every strategy loses money after 30 basis points of round-trip costs. Market design also plays
a part at these frequencies. Cryptocurrency venues that differ in trading speed segment traders, and the difference
raises fees \citep{back2022segmented}; post-trade transparency delays price discovery but makes it complete once it
occurs \citep{kakhbod2020dynamic}. Perpetual futures, the most popular cryptocurrency derivatives, deviate from their
no-arbitrage prices by more than currency futures do, with deviations that comove across coins and shrink over time
\citep{he2022perpetual}. On social media, most financial influencers are unskilled or antiskilled, their optimistic
posts precede price reversals, and the less skilled have more followers
\citep{kakhbod2023finfluencers,kakhbod2025finfluencerscepr}. On Polymarket, a blockchain-based prediction market, new
contracts that split an existing claim mainly draw in new investors and expand speculative positions
\citep{kakhbod2026polymarket}. We cover horizons from one hour to one week, between the minute-level tests of
\citet{jaquart2021short} and the daily and weekly regressions of \citet{liu2021risks}, with an eight-year test
period. Our inputs include derivatives positioning (funding rates and open interest), which does not forecast
direction in our sample.

\paragraph{Instability, regimes and change points.}
Return predictors are unstable. In \citet{welch2008comprehensive}, almost no equity-premium predictor beats the
historical mean out of sample over the three decades to 2004, much of the in-sample success of the others comes from
the 1973--75 oil shock, and parameter-stability tests reject for nearly all of them. Combining forecasts across
predictors makes out-of-sample gains more consistent \citep{rapach2010out}. Breaks also turn the choice of estimation
window into a bias--variance trade-off. Data from before a break bias the forecast but reduce its variance, so they
help when the break is small, the signal-to-noise ratio is low or the post-break sample is short, and averaging
forecasts across windows works well when the size of the break is uncertain \citep{pesaran2007selection}.
\citet{pesaran2002market} apply window selection to market timing. Regime-switching models treat breaks as recurrent
states \citep{hamilton1989new,ang2012regime}, and Bayesian online change-point detection updates the probability of a
break as each observation arrives \citep{adams2007bayesian}. \citet{wood2022slow} feed the location and severity of
a Gaussian-process change point into a deep momentum network trained on the Sharpe ratio, which raises the strategy's
Sharpe ratio by about a third over 1995--2020 and by about two thirds over 2015--2020. \citet{li2024automatic} recast
change-point detection as supervised classification: a neural network trained on simulated series can represent
CUSUM-type tests, with an error bound that shrinks as the training sample grows. Changing risk also shapes decisions.
Firms time precautionary issuance, payout and investment to variation in recession risk, small firms less than large
ones \citep{kakhbod2026storm,kakhbod2023stormssrn}. Worsening public news changes how much investors gain from private
information, which can amplify a crisis \citep{ahnert2017information,ahnert2016informationssrn}. Since Volcker, the
Federal Reserve has responded more aggressively to inflation it attributes to demand
\citep{kakhbod2026fedmind,kakhbod2025fedmindssrn}, and the tightening that began in 2022 cut mortgage lending mainly
through debt-to-income limits \citep{bosshardt2024credit,bosshardt2023creditnber,bosshardt2023creditssrn}. Our sample
spans the 2020 crash, the 2021 boom, the 2022 tightening and the spot-ETF period, and the share of up-days moves
between 42\% and 66\% across quarters. The gain from an expanding window (Section~\ref{sec:ext}) is the window
trade-off of \citet{pesaran2007selection} at work, and our change-point features follow \citet{li2024automatic} and
\citet{wood2022slow}.

\paragraph{Evaluating directional forecasts.}
Direction can be predictable when the mean is not. If the expected return is positive, the probability of a positive
return falls as volatility rises, so volatility dynamics alone make signs predictable.
\citet{christoffersen2006financial} show that this dependence is weak at daily horizons, where expected returns are
tiny, and at annual horizons, where volatility is hard to forecast, and strongest in between; sign autocorrelations
and standard market-timing tests can miss it. \citet{pesaran1992simple} give a test of directional accuracy and
\citet{diebold1995comparing} a test of equal predictive accuracy. With overlapping labels we use a block bootstrap
instead \citep{kunsch1989jackknife}. We report the area under the ROC curve for ranking \citep{fawcett2006introduction}
and log loss, a strictly proper scoring rule \citep{gneiting2007proper}, for the quality of probabilities.
Margin-based and boosted models need recalibration before their scores can be read as probabilities
\citep{platt1999probabilistic,niculescu2005predicting}. Searching over many models raises the bar for significance
\citep{harvey2016cross} and the probability that the best backtest is overfit \citep{bailey2017probability}; purged
cross-validation and meta-labeling address leakage through overlapping labels and the choice of which signals to act
on \citep{lopezdeprado2018advances}. In our data the 24-hour signal is weak, as \citet{christoffersen2006financial}
would lead one to expect at a daily horizon. The stronger 1-hour signal is a short-term reversal, which points to
microstructure effects.

\paragraph{Look-ahead and point-in-time evaluation.}
Backtests can also leak information from the future. Pretrained language models can carry knowledge of the future into
a historical test \citep{sarkar2024lookahead} and recall economic data from their training period
\citep{lopezlira2025memorization}; \citet{glasserman2023lookahead} and \citet{levy2025caution} document the
consequences for return prediction and numerical reasoning, and \citet{ludwig2025llm} set out when model outputs can be
used in econometric work. Point-in-time models remove look-ahead by construction: StoriesLM \citep{sarkar2024storieslm},
ChronoBERT \citep{he2025chronologically}, DatedGPT \citep{yan2026datedgpt} and NoLBERT, a DeBERTa-v3 encoder of about
109 million parameters pretrained only on text from 1976 to 1995 that matches or beats domain-specific encoders on
standard language benchmarks \citep{kakhbod2025nolbert,kakhbod2025nolbertssrn}. NoLBERT has since been used to build
topics from financial news for the cross-section of stock returns
\citep{foley2026readingnewshindsightnolbert,prakash2026hindsight}. It has been adapted to earnings calls as
NoLBERT-Calls, which matches analysts' questions to managers' answers at least as well as encoders adapted from
FinBERT, DeBERTa or ChronoBERT; for any of these encoders, having read the test years is worth about a point of
retrieval accuracy at most \citep{foley2026nolbertcallsreadingearningscalls,prakash2026nolbertcalls}. It has also been
used to forecast which words executives will say on earnings calls, where a week before the call it adds information
to prediction-market prices \citep{foley2026nolbertcallsit,prakash2026nolbertcallsit}. Two findings of the news study
carry over to our setting: the specification with the best validation score had negative test-period Sharpe ratios,
and an equal-weight combination of all text readers and models earned net Sharpe ratios above one without beating a
price-only ensemble \citep{foley2026readingnewshindsightnolbert,prakash2026hindsight}. Topics can be built from word
counts or from contextual sentence embeddings; the embedding-based topics are more coherent, though the available tests
do not show that they forecast returns better \citep{foley2026wordcountscontexttopic,prakash2026wordcounts}. This work
belongs to a wider use of text as data in finance \citep{gentzkow2019text}, which includes narrative factors from the
\emph{Wall Street Journal} \citep{bybee2023narrative}, firms' exposure to creative destruction measured from the
similarity of their 10-K filings to other firms' new patents \citep{kakhbod2024creative,kakhbod2024creativessrn}, the
under-citation of patents with a female lead inventor estimated with a causal text model
\citep{hochberg2026patents,hochberg2023patentsnber,hochberg2022patentsssrn}, and patent claims that separate
intangibles improving a firm's own processes from those built into its products \citep{chen2023process}. Our paper
uses no text, but it applies the same discipline to prices. Labels are purged at every training boundary, every
hyperparameter is chosen inside the walk-forward, and all choices were frozen on 2019--2022 before a single run on
2023--2026. Social-media and news signals are the natural next inputs for Bitcoin, and the point-in-time encoders
above show how to add them without hindsight.

\section{Data and prediction task}\label{sec:data}
\paragraph{Data.} We use Binance BTC/USDT spot hourly bars (open, high, low, close, volume, number of trades and
taker-buy volume) from August 2017 to 4 December 2026, 81{,}393 bars from the exchange's public archive. An earlier
version of this study used KuCoin bars for 2019--2022; we keep that series for a robustness check that reproduces
the original protocol (Section~\ref{sec:robust}). The data, the code and every model prediction are public at
\url{https://github.com/Shivesh777/MFE230P}.

\begin{figure}[!htbp]
\centering\includegraphics[width=\textwidth]{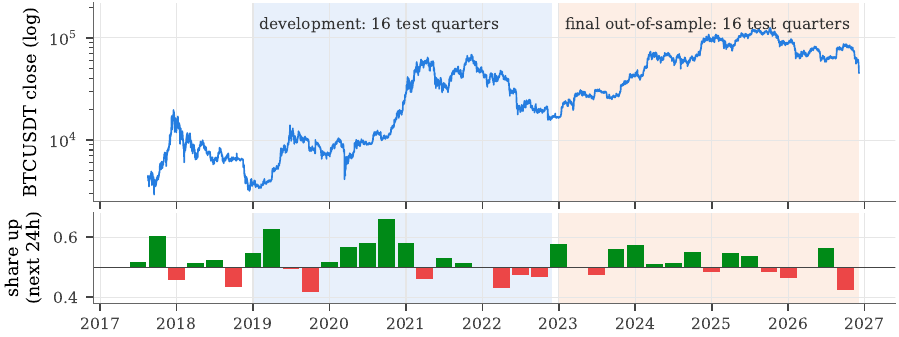}
\caption{BTC/USDT (log scale) and the share of hours whose next-24h return is positive, by quarter. Shading marks
the development period (16 quarterly test blocks, 2019--2022) and the final out-of-sample period (16 blocks,
2023--2026).}\label{fig:data}
\end{figure}

\paragraph{Target.} At each hourly close $t$ we predict $y_t=\mathbf 1\{P_{t+24\text{h}}>P_t\}$, the sign of the
next-day return, with the end point matched by clock time so that missing bars cannot shift it. Labels overlap: consecutive hours
share 23 of their 24 hours of future returns. Figure~\ref{fig:data} shows the price path and the share of up-days by
quarter, which ranges from 42\% to 66\%. This drift in the base rate matters for the results.

\paragraph{Features.} All features are causal (computed from bars closed at or before $t$) and stationary,
except the raw price in the earlier nine-feature set. The main set (FX, 25 numeric inputs) contains log returns over 1, 3,
6, 12, 24, 72 and 168 hours; three moving-average spreads; distance to the 30-day mean; a 24h $z$-score and price
acceleration; realised volatility over 12, 24 and 168 hours and their ratio; the 24h high--low range; RSI(14); a
24h efficiency ratio; drawdown from the 7-day high; 72h skewness; volume and trade-count $z$-scores; and the 24h
taker-buy imbalance. Two calendar variables, hour of day (24 levels) and weekday (7 levels), are the only
categorical inputs. Appendix Table~\ref{tab:features} gives exact definitions. The earlier nine-feature set (F9)
and the five neural change-point (CP) features of the earlier version are used in ablations.

\section{Models}\label{sec:models}
Table~\ref{tab:understanding} lists every learner, the loss it minimises (or the greedy criterion it follows), the
hyperparameters we tuned, and its textbook strengths and weaknesses. Three groups of models need inputs prepared
differently. Distance- and gradient-based models (linear, LDA/QDA, kNN, SVM, neural nets) get inputs winsorised at
the 0.5/99.5\% training quantiles and standardised, with calendar variables one-hot encoded. Tree models get raw
inputs with integer calendar codes, since splits are invariant to monotone transforms. CatBoost receives hour and
weekday as native categorical features. Tree ensembles are random forests \citep{breiman2001random}, extra trees \citep{geurts2006extremely} and
gradient-boosted trees in three implementations \citep{chen2016xgboost,ke2017lightgbm,prokhorenkova2018catboost}.
Neural nets are written in PyTorch: an MLP with 1, 3 or 5 hidden ReLU layers
trained with AdamW and early stopping, and a one-layer GRU \citep{cho2014learning} that reads the last 48 hours of five scaled
series. Classical baselines are a constant (training up-rate), a momentum rule (logit on the 24h return), an
AR($p$) model on hourly returns iterated 24 steps ahead with $p$ chosen by AIC, a local-linear-trend Kalman filter
whose 24h slope forecast is mapped to a probability with its predictive variance, and $k$-means regimes that predict
the training up-rate of the nearest cluster.

\begin{table}[p]
\centering
\caption{How each model learns, what we tuned, and when it should (not) be used. ``Here'' summarises what our
diagnostics show on hourly BTC direction. Loss = the quantity minimised during fitting; greedy tree learners minimise
an impurity criterion split by split and have no global loss.}
\label{tab:understanding}
\fontsize{7}{8.1}\selectfont
\setlength{\tabcolsep}{3pt}
\renewcommand{\arraystretch}{1.08}
\begin{tabularx}{\textwidth}{@{}>{\raggedright\arraybackslash}p{1.55cm}>{\raggedright\arraybackslash}p{2.35cm}>{\raggedright\arraybackslash}p{2.0cm}>{\raggedright\arraybackslash}X>{\raggedright\arraybackslash}X>{\raggedright\arraybackslash}p{3.3cm}@{}}
\toprule
Model & How it learns (loss) & Tuned knobs & Strengths / use when & Weaknesses / avoid when & Here \\
\midrule
Logistic regression (no penalty) & Linear log-odds; minimises log loss (convex, unique optimum) & -- & Interpretable coefficients, calibrated probabilities, fast; a must-have baseline & Unstable with collinear inputs (our trend features are highly correlated); no interactions & Pooled AUC 0.512\,/\,0.519; within quarters clearly behind ridge (0.520 vs.\ 0.542) \\
Ridge / lasso / elastic net & Log loss $+\lambda\lVert\beta\rVert_2^2$ / $\lambda\lVert\beta\rVert_1$ / mixture & $C=1/\lambda$, L1 ratio & Shrinkage trades a little bias for much less variance; lasso selects features; best when signal is weak and $p$ is moderate & Linear boundary only; lasso picks arbitrarily among correlated features & Most reliable family: ridge beats chance in 28 of 32 quarters; tuning $\lambda$ is the one search that pays \\
LDA / QDA & Generative: Gaussian class densities, shared (LDA) or separate (QDA) covariance; Bayes rule & Shrinkage / covariance regularisation & Very low variance (LDA); QDA captures volatility-dependent (quadratic) boundaries & Assumes Gaussian features; QDA singular with dummies or many features; poor calibration & QDA 2nd in development (0.530), 0.513 after; log loss 0.77--0.78 (overconfident) \\
Na\"ive Bayes & Generative, conditionally independent features & -- & Trivial to fit, tiny data needs & Independence badly violated by overlapping-window features $\Rightarrow$ extreme probabilities & Worst log loss of all models ($\approx$1.0) \\
$k$-nearest neighbours & Instance-based vote of the $k$ closest training hours (no loss) & $k$, weighting & No functional-form assumption; local regimes & Curse of dimensionality; needs scaled inputs; slow to predict; small $k$ memorises & Test AUC rises with $k$ up to thousands; then a smooth regime average, as good as ridge \\
$k$-means regimes & Unsupervised clustering (within-cluster SSE), then $P(\text{up}\mid\text{cluster})$ & number of clusters & Turns states into a categorical regime label & Clusters ignore the target; unstable across windows & Near chance (0.505\,/\,0.512): clusters of feature space do not differ in direction \\
Linear / kernel SVM & Hinge loss $+$ margin penalty; kernel (RBF, polynomial) gives a non-linear boundary & $C$, kernel, $\gamma$ & Robust to outliers in feature space (only support vectors matter); flexible boundary with RBF & No probabilities (needs Platt scaling); $O(n^2)$ training; sensitive to $\gamma$ & RBF best in development (0.539), 0.503 after; 82--89\% of points are support vectors \\
Decision tree & Greedy recursive splits minimising Gini impurity (no global loss) & depth, min leaf & Interactions and thresholds for free; readable & Very high variance: a slightly different sample gives a different tree & Peaks at depth 5 (0.54); deeper trees memorise (train AUC 1, test 0.51) \\
Random forest / extra trees & Average of de-correlated deep trees (bootstrap + feature subsampling; extra trees also random split points) & depth, min leaf, features per split & Averaging removes much of the tree variance; little tuning needed; strong default for tabular data & Still memorises with small leaves; averages extrapolate poorly to new price levels & Test AUC flat in leaf size; extra trees among the most stable (28 of 32 quarters) \\
Gradient boosting (XGBoost, LightGBM) & Additive trees fitted to the gradient of the log loss; shrinkage, subsampling, $L_1/L_2$ on leaves & learning rate, depth / leaves, rounds (early stopping), subsampling, $\lambda$ & State of the art on structured data with real signal and interactions & Low bias by design, so it chases noise when signal-to-noise is tiny; many interacting knobs & Largest train--test gap (0.77--0.80 vs.\ 0.51--0.52); library defaults beat tuned \\
CatBoost & Boosting with ordered target statistics for categorical features and symmetric (oblivious) trees & as above $+$ depth, $L_2$, random strength & Built for many high-cardinality categoricals (customer ID, zip code); ordered boosting reduces target leakage & Our only categoricals are hour (24 levels) and weekday (7): one-hot handles these equally well & Like other boosting; native categoricals no better than one-hot (0.525 vs.\ 0.537) \\
MLP (1, 3, 5 layers) & Stacked affine maps $+$ ReLU; log loss by back-propagation (non-convex) & width, dropout, weight decay, learning rate, epochs (early stopping) & Universal approximator; scales to large data & Needs much more data than we have; many local optima; sensitive to tuning and seed & Width irrelevant under early stopping; the only model still gaining from 4 years of data \\
GRU (48h sequence) & Recurrent net reading raw hourly sequences & width, dropout, decay, lr & Learns its own features from sequences & Data hungry; slow; easy to overfit & 0.519\,/\,0.507: no gain over hand-made features \\
AR($p$), Kalman trend & Gaussian likelihood of linear time-series models (Box--Jenkins; state-space filter) & order $p$ (AIC); noise variances (MLE) & Principled, few parameters, uncertainty included & Linear, Gaussian, one variable; hourly returns are close to white noise & AR at chance; Kalman trend is contrarian within quarters (AUC 0.44--0.45) \\
\bottomrule
\end{tabularx}
\end{table}

\section{Validation protocol}\label{sec:protocol}
\paragraph{Walk-forward with purging.} Test blocks are calendar quarters. For each block the model sees the
preceding 365 days. A training hour is used only if its 24h label is complete before the first test hour, which
removes leakage through overlapping labels. Inside the window, the last 20\% (also purged) is a validation block.
This gives 16 development blocks (2019Q1--2022Q4, \nDevRows{} test hours) and 16 final blocks (2023Q1--2026Q4,
\nOosRows{} test hours). The training window slides, so every model is refitted each quarter.

\paragraph{Tuning.} Every model gets the same treatment: \nTrials{} trials of the tree-structured Parzen estimator \citep{bergstra2011algorithms}
in Optuna \citep{akiba2019optuna} per block, minimising validation log loss over the search spaces in Appendix Table~\ref{tab:spaces}. Boosting and
neural nets use the validation block for early stopping. The selected setting is refitted on the full window, with
the number of boosting rounds or epochs scaled by the larger sample. SVMs output margins, not probabilities. We map
margins to probabilities with Platt scaling \citep{platt1999probabilistic} fitted on the validation block. ``Default'' runs use library
defaults with no tuning.

\paragraph{Metrics and uncertainty.} The headline metric is the area under the ROC curve (AUC) of test-block
predictions pooled over all blocks. AUC measures ranking skill and does not depend on a threshold. We also report
directional accuracy, log loss (probability quality; a constant forecast of 0.5 scores 0.693) and the
mean of the per-block AUCs, which measures within-quarter ranking. Hourly labels overlap, so we compute 95\%
intervals with a block bootstrap that resamples whole calendar weeks \citep{kunsch1989jackknife}. The same resamples give paired
intervals for differences against the ridge logit.

\section{Results}\label{sec:results}
\subsection{The model comparison}\label{sec:main}
\begin{figure}[!htbp]
\centering\includegraphics[width=\textwidth]{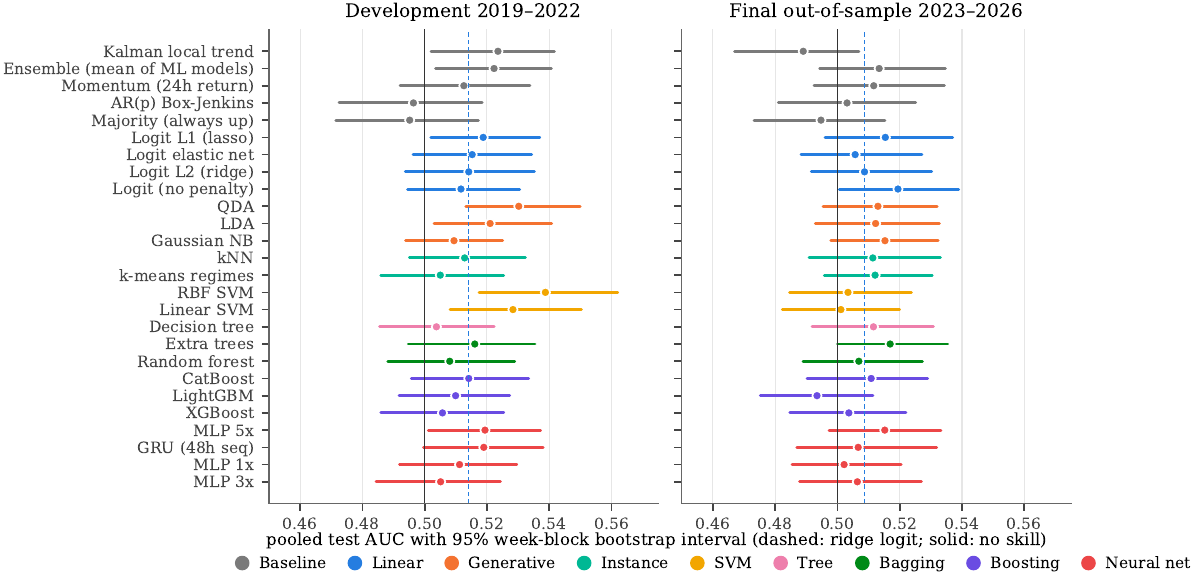}
\caption{Pooled test AUC and 95\% week-block bootstrap intervals, by model family. The development ranking (left)
does not carry over to the untouched final period (right).}\label{fig:models}
\end{figure}

Table~\ref{tab:main} and Figure~\ref{fig:models} report results for the tuned models. We draw three conclusions.

\emph{Skill is small and the ranking does not survive.} In development, pooled AUCs range from 0.50 (single tree,
AR, constant) to \devSVMauc{} (RBF SVM). Eight intervals exclude 0.5, with lower bounds of 0.501--0.517: the RBF
SVM, QDA, the linear SVM, LDA, the lasso, the 5-layer MLP, the Kalman filter and the ensemble. Only QDA is (barely)
better than the ridge logit on a paired test. In the final period the RBF SVM drops to
\oosSVMauc{}, QDA to 0.513 and LDA to 0.512. The top of the development ranking is mostly the winner's curse: with 24
models and intervals $\pm0.02$ wide, the maximum of 24 noisy draws is biased upward \citep{cawley2010overfitting}. The models that
hold up are the boring ones: lasso and ridge logits, extra trees, kNN and the momentum rule, all around 0.51--0.52 in
both periods. An equal-weight average of all tuned ML models is in the top third in both periods (0.522 and 0.513),
which is what one expects when most models carry the same weak signal plus independent noise.

\emph{Nothing beats a constant on probability quality.} The constant forecast has log loss \devMajLL{} and \oosMajLL{}.
The best learners tie it (lasso, extra trees, momentum), and none improves on it. Accuracy is at most 52.4\% in
development and 51.4\% out of sample, against 51.4\% and 50.0\% for always predicting ``up''. Overconfident models
are punished hardest. Na\"ive Bayes (log loss $\approx1.0$) multiplies dozens of correlated likelihood ratios as if
they were independent, and QDA estimates a separate 25-dimensional covariance per class.

\begin{figure}[!htbp]
\centering\includegraphics[width=\textwidth]{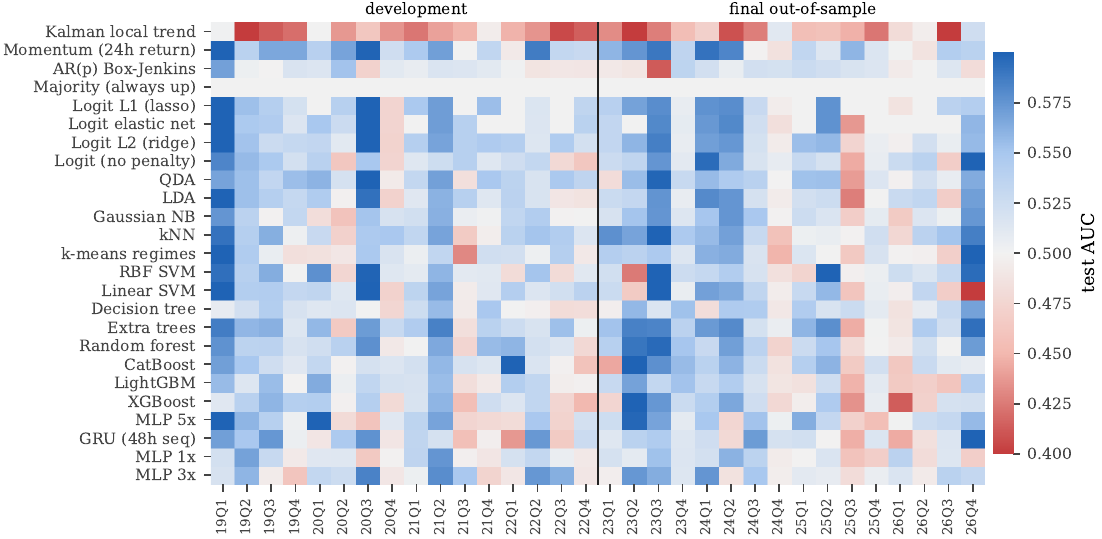}
\caption{Test AUC in each quarterly block. Blue means the model ranks that quarter's up- and down-hours better than
chance. Colours change far more across quarters (columns) than across models (rows): the quarter matters more than the model.}\label{fig:folds}
\end{figure}

\emph{Within a quarter, the signal is real.} The mean of the per-quarter AUCs is higher than the pooled AUC for
almost every model (typically 0.52--0.54 vs.\ 0.50--0.52), and the per-quarter AUC exceeds 0.5 in most quarters
(Figure~\ref{fig:folds}). Ridge is above 0.5 in \foldWinRidge{} of 32 quarters and extra trees in \foldWinET{}
(one-sided sign-test $p<10^{-4}$ for both). Pooling hurts because each model also carries a \emph{level}: the
log-loss-optimal intercept reproduces the trailing year's share of up-days, and that share changes from quarter to
quarter (Figure~\ref{fig:data}). A model that ranks hours correctly within every quarter but sits at the wrong level
in some quarters loses AUC when the quarters are pooled. The Kalman filter shows the extreme case. Its slope is
\emph{contrarian} within quarters (block AUC 0.44--0.45) but tracks the quarter's trend across quarters, so it ranks
fourth in pooled development AUC for the wrong reason, and the ranking reverses in the final period.

\begin{table}[!htbp]
\centering
\caption{Test performance of the tuned models. Pooled AUC with 95\% week-block bootstrap interval; Acc.\ =
directional accuracy (\%); LL = log loss; Gap = mean in-sample minus mean per-quarter test AUC (the
variance diagnostic of Section~\ref{sec:overfit}); Blk = per-quarter AUC averaged over the 16 quarters.}\label{tab:main}
\scriptsize\setlength{\tabcolsep}{3.2pt}
\begin{tabular}{@{}l cc rr rr c cc rr r@{}}
\toprule
& \multicolumn{6}{c}{Development 2019--2022 (\nDevRows{} hours)} && \multicolumn{5}{c}{Final out-of-sample 2023--2026 (\nOosRows{} hours)}\\
\cmidrule(lr){2-7}\cmidrule(l){9-13}
Model & AUC & 95\% CI & Acc. & LL & Gap & Blk && AUC & 95\% CI & Acc. & LL & Blk\\
\midrule
Kalman local trend & 0.524 & [0.502, 0.542] & 52.2 & 0.697 & 0.06 & 0.443 &  & 0.489 & [0.467, 0.507] & 50.2 & 0.707 & 0.449 \\
Ensemble (mean of ML models) & 0.522 & [0.504, 0.541] & 52.0 & 0.697 & -- & -- &  & 0.513 & [0.494, 0.535] & 50.8 & 0.699 & -- \\
Momentum (24h return) & 0.513 & [0.492, 0.534] & 52.0 & 0.694 & -0.01 & 0.550 &  & 0.512 & [0.492, 0.534] & 51.4 & 0.692 & 0.538 \\
AR(p) Box-Jenkins & 0.496 & [0.472, 0.518] & 50.8 & 0.729 & 0.00 & 0.510 &  & 0.503 & [0.481, 0.525] & 51.2 & 0.725 & 0.504 \\
Majority (always up) & 0.495 & [0.472, 0.517] & 51.4 & 0.695 & 0.00 & 0.500 &  & 0.495 & [0.473, 0.515] & 50.0 & 0.694 & 0.500 \\
\addlinespace[2pt]
Logit L1 (lasso) & 0.519 & [0.502, 0.537] & 51.7 & 0.696 & 0.02 & 0.535 &  & 0.515 & [0.496, 0.537] & 51.4 & 0.694 & 0.532 \\
Logit elastic net & 0.515 & [0.496, 0.534] & 51.8 & 0.698 & 0.03 & 0.534 &  & 0.506 & [0.488, 0.527] & 50.3 & 0.695 & 0.522 \\
Logit L2 (ridge) & 0.514 & [0.494, 0.535] & 51.7 & 0.697 & 0.04 & 0.542 &  & 0.509 & [0.492, 0.530] & 50.6 & 0.695 & 0.532 \\
Logit (no penalty) & 0.512 & [0.494, 0.530] & 50.6 & 0.712 & 0.09 & 0.520 &  & 0.519 & [0.501, 0.539] & 51.0 & 0.708 & 0.530 \\
\addlinespace[2pt]
QDA & 0.530 & [0.513, 0.550] & 52.3 & 0.779 & 0.06 & 0.541 &  & 0.513 & [0.495, 0.532] & 50.7 & 0.766 & 0.528 \\
LDA & 0.521 & [0.503, 0.541] & 52.1 & 0.707 & 0.07 & 0.531 &  & 0.512 & [0.493, 0.533] & 50.7 & 0.706 & 0.524 \\
Gaussian NB & 0.509 & [0.494, 0.525] & 50.5 & 0.997 & 0.05 & 0.520 &  & 0.515 & [0.498, 0.532] & 51.2 & 0.983 & 0.525 \\
\addlinespace[2pt]
kNN & 0.513 & [0.495, 0.532] & 51.7 & 0.698 & 0.18 & 0.532 &  & 0.511 & [0.491, 0.533] & 50.8 & 0.696 & 0.537 \\
k-means regimes & 0.505 & [0.486, 0.525] & 51.9 & 0.698 & 0.03 & 0.515 &  & 0.512 & [0.496, 0.530] & 51.0 & 0.696 & 0.519 \\
\addlinespace[2pt]
RBF SVM & 0.539 & [0.517, 0.562] & 52.4 & 0.714 & 0.28 & 0.530 &  & 0.503 & [0.485, 0.524] & 49.3 & 0.768 & 0.526 \\
Linear SVM & 0.528 & [0.508, 0.550] & 51.8 & 0.702 & 0.05 & 0.537 &  & 0.501 & [0.482, 0.520] & 49.4 & 0.709 & 0.513 \\
\addlinespace[2pt]
Decision tree & 0.504 & [0.486, 0.522] & 50.1 & 0.705 & 0.06 & 0.511 &  & 0.512 & [0.492, 0.531] & 51.1 & 0.706 & 0.524 \\
\addlinespace[2pt]
Extra trees & 0.516 & [0.495, 0.535] & 52.0 & 0.696 & 0.25 & 0.537 &  & 0.517 & [0.500, 0.535] & 50.9 & 0.695 & 0.542 \\
Random forest & 0.508 & [0.488, 0.529] & 51.3 & 0.700 & 0.13 & 0.529 &  & 0.507 & [0.489, 0.527] & 50.0 & 0.696 & 0.533 \\
\addlinespace[2pt]
CatBoost & 0.514 & [0.496, 0.533] & 51.2 & 0.704 & 0.24 & 0.525 &  & 0.511 & [0.490, 0.529] & 50.4 & 0.713 & 0.525 \\
LightGBM & 0.510 & [0.492, 0.527] & 50.8 & 0.709 & 0.25 & 0.523 &  & 0.493 & [0.475, 0.511] & 49.1 & 0.710 & 0.510 \\
XGBoost & 0.506 & [0.486, 0.525] & 50.4 & 0.710 & 0.25 & 0.515 &  & 0.504 & [0.485, 0.522] & 50.1 & 0.706 & 0.513 \\
\addlinespace[2pt]
MLP 5x & 0.519 & [0.501, 0.537] & 51.8 & 0.707 & 0.10 & 0.522 &  & 0.515 & [0.497, 0.533] & 51.1 & 0.700 & 0.526 \\
GRU (48h seq) & 0.519 & [0.500, 0.538] & 51.3 & 0.710 & 0.08 & 0.519 &  & 0.507 & [0.487, 0.532] & 50.7 & 0.722 & 0.515 \\
MLP 1x & 0.511 & [0.492, 0.530] & 50.9 & 0.698 & 0.06 & 0.515 &  & 0.502 & [0.485, 0.520] & 50.7 & 0.701 & 0.510 \\
MLP 3x & 0.505 & [0.484, 0.524] & 50.3 & 0.702 & 0.07 & 0.524 &  & 0.506 & [0.488, 0.527] & 50.4 & 0.709 & 0.521 \\
\bottomrule

\end{tabular}
\end{table}

\subsection{Why flexible models do not win: variance and noisy selection}\label{sec:overfit}
\begin{figure}[!htbp]
\centering\includegraphics[width=\textwidth]{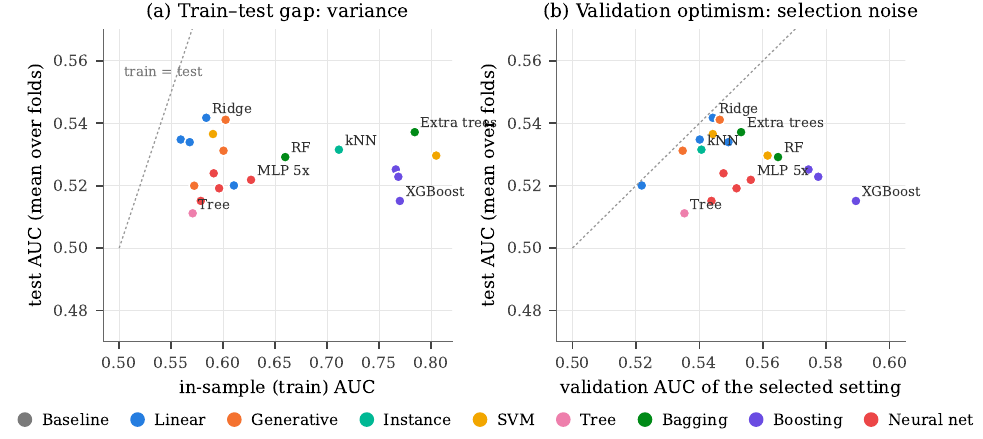}
\caption{(a) In-sample vs.\ test AUC (means over the 16 development quarters): the horizontal distance to the
diagonal is overfitting. (b) Validation AUC of the hyperparameters Optuna selected vs.\ realised test AUC: the
vertical distance below the diagonal is optimism from selecting on a noisy validation block.}\label{fig:overfit}
\end{figure}

Figure~\ref{fig:overfit}(a) plots each model's in-sample AUC against its test AUC. The low-bias families sit far
to the right. Boosted trees average 0.75--0.80 in-sample AUC, extra trees 0.71--0.78 and the RBF SVM 0.78--0.81, yet their
test AUC is no higher than that of the ridge logit, whose in-sample AUC is only 0.58. With hourly BTC features the
Bayes-optimal classifier is itself close to a coin flip. Any capacity beyond a few effective parameters is spent
fitting noise. In bias--variance terms, these models remove a bias that is already small and add variance.

\begin{figure}[!htbp]
\centering\includegraphics[width=\textwidth]{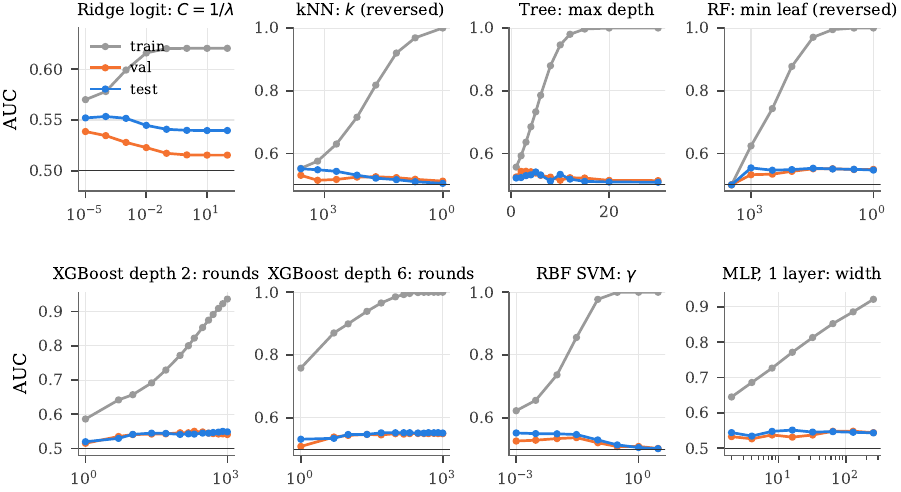}
\caption{Complexity curves: mean AUC over 8 development quarters on the inner-training block (grey), the
validation block (orange) and the test block (blue) as one hyperparameter varies. Axes for kNN's $k$ and the forest's
minimum leaf size are reversed so that complexity increases to the right.}\label{fig:complexity}
\end{figure}

The complexity curves in Figure~\ref{fig:complexity} sweep one hyperparameter at a time (inner-train fit,
8 development quarters) and show the classical picture only for single learners. A single tree improves up to depth 5
(test 0.541) and then decays to 0.51 as training AUC goes to 1. With $k=1$, kNN memorises the sample (train AUC 1.0,
test 0.505); its test AUC rises monotonically with $k$ up to 4{,}000 neighbours (0.551), where kNN has become a smooth
average over broad regimes. The ridge logit improves monotonically with the penalty (test 0.540 at $C=100$, 0.552 at
$C=10^{-5}$): the best linear model is one whose coefficients are shrunk almost to zero, except for a few dominant
directions. The RBF SVM shows the same trade-off through the kernel width. A wide kernel ($\gamma\le0.03$) gives test
AUC 0.55. As $\gamma$ grows, each support vector influences only its immediate neighbourhood, training AUC reaches 1.0
and test AUC falls to 0.50.

Random forests and boosting behave differently. Their test curve is \emph{flat} at 0.547--0.554, whether leaves hold
one observation (train AUC 1.0) or a thousand, and over 25 to 1{,}000 boosting rounds at depth 2 or 6. Averaging many
trees (bagging) or shrinking each tree's contribution (boosting with a small learning rate) cancels most of the
variance of the individual trees, so capacity does not matter here. A one-layer MLP behaves the same way: from 2 to
256 hidden units, training AUC climbs from 0.65 to 0.92 while test AUC stays at 0.54--0.55, because early stopping and
weight decay cap the effective capacity.

If capacity barely matters, why do the tuned ensembles in Table~\ref{tab:main} trail these fixed settings (tuned
XGBoost block AUC 0.515 vs.\ about 0.55 here, on the same quarters)? The answer is in
Figure~\ref{fig:overfit}(b). The validation block holds about 1{,}740 overlapping hours, roughly 72 independent
days, so its AUC has a standard error of about 0.03. Thirty Optuna trials pick the setting whose validation score
was luckiest. The selected validation AUC (0.57--0.59 for boosting) then overstates test AUC by 0.05--0.07, and the
chosen setting is close to random. Sometimes it is degenerate: in some quarters the lasso and the forest picked
settings so regularised that they predicted a constant (block AUC exactly 0.5). This is \emph{overfitting of the
model-selection step} \citep{cawley2010overfitting}. It comes from the data, and a better optimiser would not fix it.

\subsection{Does tuning help? Defaults, more validation data, and the loss}\label{sec:tuning}
Table~\ref{tab:tuning} compares three ways of setting hyperparameters on the same 16 development quarters: library
defaults, the main protocol (30 TPE trials on one validation block) and a more careful search that averages
validation log loss over three successive purged blocks (``3-block CV'', 20 trials).

\begin{table}[!htbp]
\centering
\caption{Does tuning help? Mean quarterly test AUC (development; pooled AUC in parentheses) and the mean validation
AUC of the selected setting (for 3-block CV, on the most recent block). Defaults: scikit-learn / library defaults (XGBoost 100 rounds, CatBoost 1{,}000;
MLP epochs still early-stopped).}\label{tab:tuning}
\scriptsize\setlength{\tabcolsep}{4pt}
\begin{tabular}{@{}l ccc cc@{}}
\toprule
& \multicolumn{3}{c}{Test AUC: quarterly mean (pooled)} & \multicolumn{2}{c}{Validation AUC of chosen setting}\\
\cmidrule(lr){2-4}\cmidrule(l){5-6}
Model & Default & Tuned (1 block) & Tuned (3-block CV) & 1 block & 3-block CV\\
\midrule
Logit L2 (ridge) & 0.520 (0.512) & 0.542 (0.514) & 0.539 (0.513) & 0.544 & 0.548 \\
Logit L1 (lasso) & 0.521 (0.512) & 0.535 (0.519) & -- & 0.540 & -- \\
Logit elastic net & 0.520 (0.512) & 0.534 (0.515) & 0.505 (0.506) & 0.549 & 0.525 \\
kNN & 0.521 (0.519) & 0.532 (0.513) & 0.530 (0.508) & 0.541 & 0.537 \\
RBF SVM & 0.526 (0.526) & 0.530 (0.539) & -- & 0.562 & -- \\
Random forest & 0.528 (0.515) & 0.529 (0.508) & -- & 0.565 & -- \\
Extra trees & 0.531 (0.519) & 0.537 (0.516) & -- & 0.553 & -- \\
XGBoost & 0.530 (0.515) & 0.515 (0.506) & 0.530 (0.512) & 0.589 & 0.548 \\
LightGBM & 0.519 (0.506) & 0.523 (0.510) & 0.520 (0.501) & 0.577 & 0.553 \\
CatBoost & 0.531 (0.517) & 0.525 (0.514) & 0.526 (0.511) & 0.574 & 0.571 \\
MLP 1x & 0.530 (0.520) & 0.515 (0.511) & 0.521 (0.513) & 0.544 & 0.536 \\
MLP 3x & 0.548 (0.528) & 0.524 (0.505) & 0.534 (0.508) & 0.548 & 0.539 \\
MLP 5x & 0.547 (0.528) & 0.522 (0.519) & -- & 0.556 & -- \\
\bottomrule

\end{tabular}
\end{table}

We see three patterns. (i) \emph{Tuning pays for penalised linear models.} The default ridge ($C=1$) is
effectively unpenalised; searching for a strong penalty raises quarterly AUC from 0.520 to 0.542 (lasso: 0.521 to
0.535). Elastic nets are also among the most tunable learners in the benchmark of \citet{probst2019tunability}. This is the one knob whose validation curve has a clear, monotone shape (Figure~\ref{fig:complexity}).
(ii) \emph{For trees, boosting and MLPs, defaults are as good or better.} Default XGBoost reaches 0.530 against
0.515 tuned, the default 3-layer MLP 0.548 against 0.524, and default random forests and CatBoost tie their tuned
versions even with training AUCs of 1.0. The complexity curves explain this: the test surface is flat, so search can
only add selection noise. Boosting does gain from tuning on the classification benchmarks of
\citet{probst2019tunability}; here the validation signal is too noisy for a search to find that gain. (iii) \emph{More validation data reduces optimism and helps a little.} Averaging over three
blocks pulls XGBoost's selected validation AUC down from 0.589 to 0.548, close to its realised test AUC, and raises its
test AUC to 0.530 (0.522 out of sample, from 0.513). It does little for models whose selection was already stable.
The lesson is to tune only what has a clear validation signal (the penalty) and to fix the rest at standard values.
Searching a large space on a short, noisy validation block does more harm than good.

\subsection{Is it too little data, or the wrong features?}\label{sec:data_more}
\begin{figure}[!htbp]
\centering\includegraphics[width=0.6\textwidth]{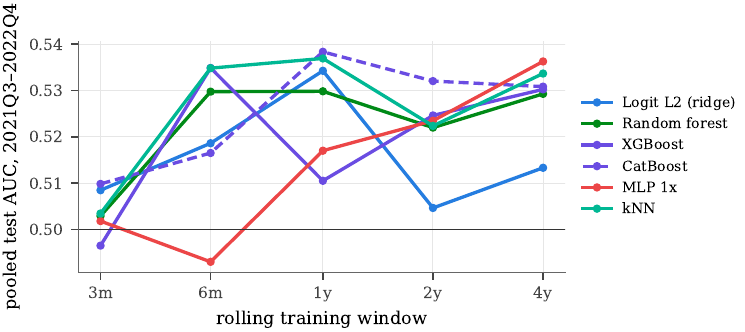}
\caption{Learning curves: pooled test AUC (2021Q3--2022Q4) against the length of the rolling training window. Each
point re-tunes the model on its own window.}\label{fig:learning}
\end{figure}

\emph{More history.} Figure~\ref{fig:learning} varies the rolling training window from 3 months to 4 years for
six models (test quarters 2021Q3--2022Q4, so the 4-year window starts in 2017). Three months is clearly too little:
every model is near chance. Beyond 6--12 months the curves are flat within noise (pooled AUC 0.51--0.54 for all models except the MLP). The
in-sample AUC falls steadily as the window grows (CatBoost from 0.84 to 0.67, ridge from 0.65 to 0.55), so more data
does what it should and shrinks the variance. But there is no additional signal for the lower variance to reveal,
and older data come from a different market. The one exception is the one-layer MLP, the most data-hungry model,
which is the only one still improving at four years (0.502 to 0.536 pooled). That is consistent with neural nets
being the family that would gain most from a larger sample, for example many assets at once.

\emph{More or fewer features.} The 25-feature set does not beat the original nine. On the same development quarters,
quarterly AUC with F9 vs.\ FX is 0.551 vs.\ 0.542 for ridge, 0.549 vs.\ 0.529 for the random forest, 0.542 vs.\ 0.515
for XGBoost and 0.543 vs.\ 0.525 for CatBoost. Extra weakly informative columns mainly give trees more ways to split
on noise. Replacing the non-stationary raw price by its distance to the 30-day mean (F9S) changes little at a
one-year window, because the price level varies less within a year than across years. It is still the right
choice for any model that must extrapolate to unseen price levels. Taken together, the binding constraint is
signal, not sample size or feature count.

\subsection{Loss functions and SVM kernels}\label{sec:loss}
\begin{figure}[!htbp]
\centering\includegraphics[width=\textwidth]{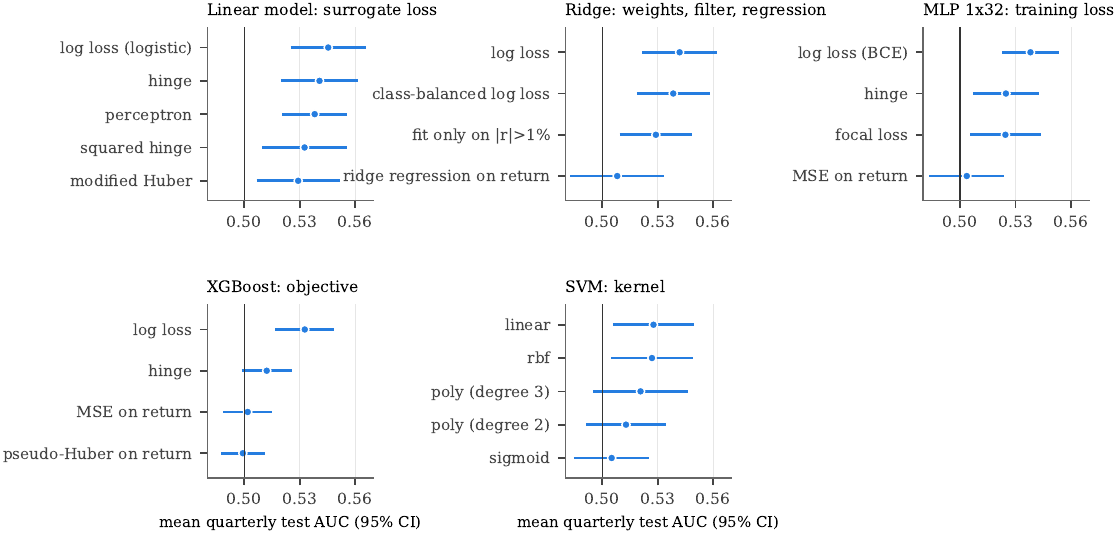}
\caption{Losses, objectives, sample weights and kernels: mean quarterly test AUC over the 16 development quarters,
with 95\% intervals across quarters.}\label{fig:losses}
\end{figure}

Figure~\ref{fig:losses} varies one design choice at a time (inner-train fits, all 16 development quarters,
mean quarterly AUC with a 95\% interval across quarters). We use the quarterly AUC here because it isolates ranking
skill from the level problem of Section~\ref{sec:main}.

\emph{Surrogate losses barely matter for a linear model.} Log loss (0.545), hinge (0.541), perceptron
(0.538), squared hinge (0.533) and modified Huber (0.529) differ by less than one standard error. All are convex
surrogates of the 0--1 loss and lead to nearly the same hyperplane when the classes overlap this much. Log loss is
the natural default because it also yields probabilities.

\emph{Classify, don't regress.} Fitting the 24h \emph{return} by least squares and trading its sign is
clearly worse: ridge regression gives 0.508, an MLP with MSE 0.504 and XGBoost with squared or pseudo-Huber error
0.50. BTC returns are fat-tailed, so a handful of crash and squeeze days dominate a squared loss. The binary label
caps every observation's influence.

\emph{Exotic classification losses do not help.} Focal loss \citep{lin2017focal}, built to focus on hard examples
in imbalanced vision data, and hinge loss both trail log loss for the MLP (0.524--0.525 vs.\ 0.538). With a
balanced target and no ``easy'' examples, re-weighting toward hard cases only up-weights noise.

\emph{Re-weighting and label filters.} Class-balanced weights leave quarterly ranking unchanged (0.538 vs.\
0.542) but raise pooled AUC from 0.507 to 0.529, because they remove the stale base rate from the intercept. The
earlier version's choice of fitting only on moves larger than 1\% throws away a third of the training hours and lowers AUC (0.529).

\emph{Kernels.} Linear (0.528) and RBF (0.527) SVMs tie; polynomial kernels of degree 2 and 3 are worse
(0.513, 0.521) and the sigmoid kernel, which is not positive definite, is at chance (0.505). The decisive diagnostic
is the number of support vectors: 82--89\% of the $\approx$6{,}900 training hours end up on or inside the margin.
When nearly every point is a support vector, the data have no margin to find, and a more flexible kernel only
bends the boundary around noise.

\subsection{CatBoost and categorical inputs}\label{sec:catboost}
The earlier version of this study used CatBoost without giving a reason, so we test what CatBoost is designed for. CatBoost's distinctive
feature is how it encodes categorical inputs. Each level is replaced by an \emph{ordered} target statistic, the
smoothed up-rate among earlier rows with the same level, which avoids the target leakage of naive mean encoding. This
matters for high-cardinality categories (zip codes, merchant or borrower IDs in credit scoring) that one-hot encoding
would blow up into thousands of sparse columns. Our only categorical inputs are hour of day and weekday. Feeding them
to CatBoost natively (mean quarterly AUC 0.525), one-hot encoded (0.537) or not at all (0.526) makes no difference
beyond noise. Dropping the calendar also leaves ridge (0.542 vs.\ 0.540), the forest (0.529 vs.\ 0.528) and XGBoost
(0.515 vs.\ 0.519) unchanged. It \emph{helps} the MLP (0.515 to 0.534), for which the 31 dummy columns are pure extra
variance. Bitcoin trades around the clock and its 24h-ahead direction has no usable intraday seasonality. Here
CatBoost is simply a well-regularised boosting library (symmetric trees, ordered boosting), and it performs like the
other boosted models.

\subsection{Change-point features and meta-labeling}\label{sec:cp}
The earlier version of this study proposed a two-stage design (Appendix~\ref{app:cp}). A neural network trained
only on simulated series scores the chance that the last 32 hours contain a structural break, and four descriptors
summarise the segment since the last alarm. These five features can enter the direction model, or a meta-labeling
gate \citep{lopezdeprado2018advances} that learns when to trust the primary forecast. We test both placements on the new data, with the
same detector weights.

\emph{As inputs.} Adding the five change-point columns to the nine original features (F9) or to FX changes pooled
development AUC by between $-0.010$ and $+0.005$ across ridge, random forest, XGBoost, CatBoost and the MLP. Every
paired 95\% interval contains zero, and the mean quarterly AUC falls in six of the ten comparisons.
Out of sample the differences are again within $\pm0.01$ and every interval contains zero (ridge $-0.001$,
XGBoost $0.000$, CatBoost $+0.005$, random forest $+0.008$, MLP $+0.010$).

\begin{figure}[!htbp]
\centering\includegraphics[width=\textwidth]{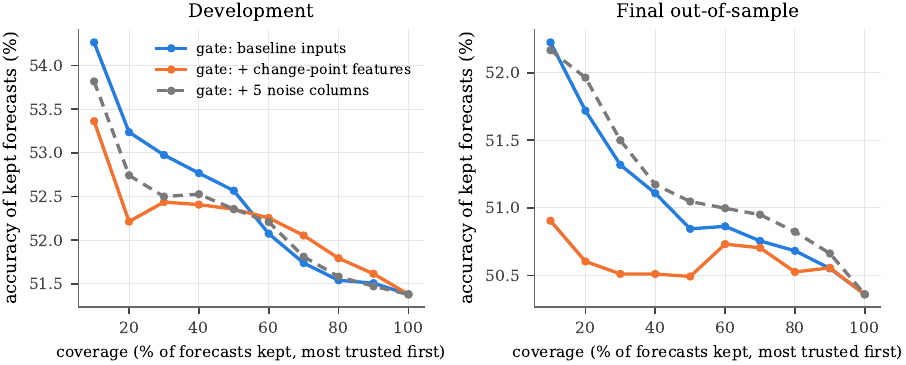}
\caption{Meta-labeling gate: directional accuracy of the most-trusted forecasts as coverage falls, pooled over five
primary models (ridge, random forest, XGBoost, CatBoost, MLP). Adding the change-point features (orange) is no
better than adding five columns of random noise (grey, dashed).}\label{fig:meta}
\end{figure}

\emph{As a gate.} For each primary model we train a random-forest gate on that model's \emph{out-of-sample}
predictions from earlier quarters (expanding window), to predict whether its sign is correct. Its inputs are the
probability, its distance from 0.5 and three volatility and trend descriptors, with or without the five change-point
columns. As a placebo we also add five columns of Gaussian noise. Figure~\ref{fig:meta} sorts each quarter's forecasts
by the gate's trust score. A gate can lift accuracy a little at low coverage: the 10\% most-trusted development
forecasts are 54.3\% correct against 51.4\% for all of them. But the change-point gate is never better than the
noise gate by more than 0.2 points, and in the final period it is the worst of the three at every coverage below 100\% (gate AUC for correctness
\gateCP{} vs.\ \gateNoise{} for noise and \gateBase{} for the baseline gate). Selective prediction shows the same
pattern as before: a slightly better retained subset is easy to find in development and does not survive.

Why does a detector with a synthetic test AUC of 0.61 add nothing? It answers a different question. A break in mean,
variance or autocorrelation within the last 32 hours says nothing about the \emph{sign} of the next 24, and it does
not tell us whether a particular forecast is right. On real BTC returns the score is also not a cleaner
volatility measure (rank correlation 0.15 with 24h realised volatility). It behaves like an additional noisy
summary of the last 32 hours.

\subsection{Robustness: the original protocol}\label{sec:robust}
The earlier version's experiments used a different design: KuCoin bars, four sliding outer folds of roughly a year of
training each (with about 50\% overlap between neighbouring windows) and 2{,}318 test hours each, the nine F9
features, and primary models fitted only on moves larger than $\pm1\%$. We re-ran the whole zoo under exactly
those folds and that filter (9{,}272 test hours). The conclusions do not change, but the noise is larger, as expected
with four test quarters instead of 32. Pooled AUCs span 0.475 (random forest) to 0.577 (linear SVM), and the
ordering shuffles relative to Table~\ref{tab:main}. Balanced accuracies for the three tree ensembles of the earlier
version are 48.2\% (RF), 51.8\% (XGBoost) and 47.4\% (CatBoost), against 51.0\%, 51.1\% and 52.6\% reported there for
the same baseline arm, all within noise of 50\%. Adding the change-point features moves AUC by $-0.020$ to $+0.002$
for the five models we tested. Four folds are too few to rank 20 models. That is why the main analysis uses 16
quarterly blocks per period and reports intervals.

\subsection{Extensions: more history, faster retraining, new information, other horizons}\label{sec:ext}
\begin{figure}[!htbp]
\centering\includegraphics[width=\textwidth]{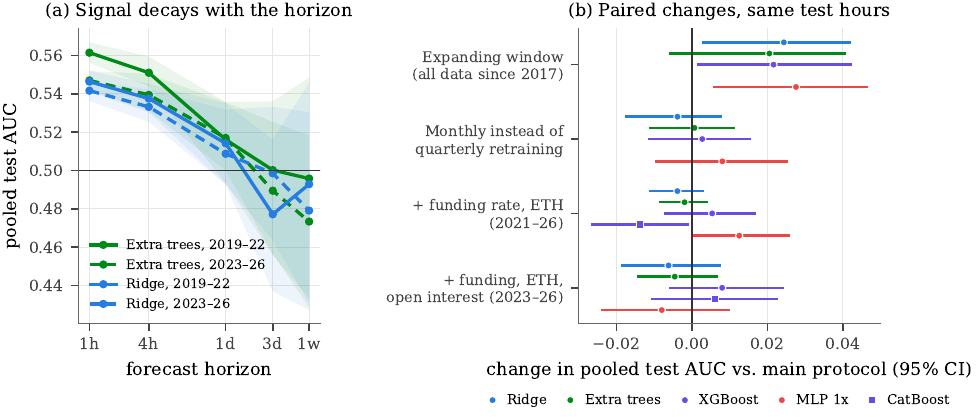}
\caption{(a) Pooled test AUC when the same features predict the sign of the return over 1 hour to 1 week (shaded:
95\% interval). (b) Paired change in pooled test AUC against the main protocol on the same test hours: expanding
training window, monthly retraining, and additional funding-rate, ETH and open-interest features.}\label{fig:extensions}
\end{figure}

We ask four further questions. Each comparison uses the same test hours and paired bootstrap intervals
(Figure~\ref{fig:extensions}).

\emph{All the history.} Replacing the one-year rolling window with an expanding window that keeps every bar since
August 2017 (up to nine years) raises pooled 2023--26 AUC by 0.02--0.03 for all four models tried: ridge 0.509 to
0.533, extra trees 0.517 to 0.537, XGBoost 0.504 to 0.525 and the MLP 0.502 to 0.530. The interval excludes zero for
three of them. The mean \emph{quarterly} AUC barely moves (ridge 0.532 to 0.534), so the gain comes from fixing the level problem of
Section~\ref{sec:main}, not from better ranking. A long window anchors the intercept at the long-run
share of up-days instead of last year's trend, which the market then reverses. This is the most useful practical
change we found, and it is consistent with Figure~\ref{fig:learning}, where pooled AUC did not deteriorate with
longer windows. It is also what the analysis of estimation windows under breaks predicts when breaks are small
relative to the noise \citep{pesaran2007selection}.

\emph{Retraining more often.} Re-tuning and refitting every month (47 refits instead of 16) changes pooled AUC by
$-0.004$ to $+0.008$, with every interval containing zero. Staleness within a quarter is not the problem.

\emph{New information.} We added the perpetual-futures funding rate \citep{he2022perpetual} (last print, 3-day mean and 30-day $z$-score),
ETH's 1h and 24h returns and the 24h change in ETH/BTC, available from 2020. We tested them on 2021--26 (24 test
quarters). From 2023 we also added futures open-interest changes and the long/short and taker-volume ratios. These
inputs could carry information about crowded positions or lead--lag effects. None of the ten model--period
comparisons improves significantly. The changes range from $-0.014$ (CatBoost, significant) to $+0.013$ (MLP, interval
touching zero), and quarterly AUC moves in both directions. On their own, ETH's 24h return and the ETH/BTC change are
mildly contrarian (rank correlation with the label $-0.07$ and $-0.06$), but this adds nothing to BTC's own 24h
reversal already in FX.

\emph{Other horizons.} Re-labelling the target from 1 hour to 1 week with the same features
(Figure~\ref{fig:extensions}a) shows where the signal lives. At 1 hour, ridge and extra trees reach pooled AUC
0.546--0.561 in development and 0.542--0.547 out of sample, with intervals of about $\pm0.005$ and AUC above 0.5 in
all 16 quarters of both periods. At 4 hours AUC is 0.533--0.551. At 24 hours it is the 0.51--0.52 of
Table~\ref{tab:main}. At 3 days and 1 week it is indistinguishable from 0.5. The 1-hour ridge model is a short-term
reversal rule: its largest weights are negative on the 24h $z$-score, RSI and the last hour's return. Such
reversals are partly bid--ask bounce and order-flow noise, and a 1-hour edge of this size may not survive trading
costs, as \citet{jaquart2021short} find for minute-level Bitcoin forecasts. It does show that the learners are not broken. They find structure where structure exists, and the 24-hour
target simply has very little.

\section{Discussion: what the comparison teaches}\label{sec:discussion}
\paragraph{Choosing a model when the signal is weak.} The textbook ranking of learners assumes there is structure to
learn, so that a flexible model's lower bias pays for its higher variance. Hourly BTC direction is close to the
opposite case. Every diagnostic points the same way: in-sample fit is unrelated to test skill
(Figure~\ref{fig:overfit}a), test AUC is flat in complexity once trees are averaged (Figure~\ref{fig:complexity}),
almost every training point becomes a support vector, and changing the loss or kernel moves results by less than
their sampling error. In this regime the useful properties are the ones that \emph{limit} variance: heavy shrinkage
(ridge or lasso), averaging (extra trees, ensembles), large neighbourhoods (kNN with $k$ in the thousands) and
priors that keep the model near a sensible default instead of searching wide hyperparameter spaces on 72 days of
validation data. Boosting, deep MLPs, the GRU and RBF SVMs are the right tools when signal-to-noise is high, the
sample is large relative to the number of interactions, and validation is reliable. None of these holds here. This
does not contradict \citet{kelly2024virtue}: their high-complexity models are ridge regressions whose variance is
controlled by shrinkage, not by search, and our heavily shrunk or averaged learners are among the most reliable
here. It does reverse the ranking that \citet{gu2020empirical} find for US stocks, where the gains from trees and
networks come from interactions estimated on a panel of thousands of stocks.

\paragraph{Where the remaining error comes from.} Hour-level ranking within a quarter is modestly but consistently
above chance (block AUC 0.52--0.54; above 0.5 in 26--28 of 32 quarters for ridge, extra trees and kNN). Most of what is
lost when quarters are pooled is the \emph{level}: the share of up-days moves between 42\% and 66\% and is not
forecastable from trailing features. Models fitted with log loss carry the training year's base rate into the test
quarter. That is a momentum bet on the base rate, and it is wrong whenever the market turns (the class-balanced logit
and the Platt-calibrated variants partially fix it). For a trader, the lesson is that these features can rank
hours within a quarter but cannot forecast the quarter's trend. The cheapest fix is to stop the intercept from chasing the recent trend: an expanding window
(Section~\ref{sec:ext}) or class-balanced fitting both raise pooled AUC.

\paragraph{Why not CatBoost, deep nets or change points?} CatBoost earns its keep when there are many
high-cardinality categorical inputs (borrower zip codes, merchant IDs), where its ordered target statistics avoid
the leakage of naive target encoding \citep{prokhorenkova2018catboost}. With 24 hours and 7 weekdays as the only categories, one-hot encoding is
just as good, and CatBoost behaves like any other boosted ensemble. Neural networks need far more data than a
365-day window of 8{,}700 heavily overlapping hourly labels, as tabular benchmarks also suggest \citep{grinsztajn2022tree}; lengthening the window does not change that
(Section~\ref{sec:data_more}). The change-point detector was trained to recognise simulated breaks. A break in
volatility or autocorrelation does not tell us the sign of the next day's return, nor whether a given forecast is
right, so it adds nothing to either stage.

\paragraph{Limitations.} We study one asset. Funding-rate, ETH and open-interest data did not help, but
order-book, on-chain or macro data might carry signal these features lack, and so might news and social-media text
if it is read with point-in-time models (Section~\ref{sec:related}). We evaluate statistical skill, not trading profit
after costs; in particular, the 1-hour signal is untested for profitability. Hyperparameter budgets are moderate (30
trials), and larger budgets would make the selection-noise problem worse unless the validation design changes. Finally, 24 models were compared, so even the final-period
intervals should be read with a multiple-comparison discount \citep{harvey2016cross,bailey2017probability}.

\section{Conclusion}\label{sec:conclusion}
Under a common, purged walk-forward protocol, \nModels{} tuned learners and six baselines all forecast Bitcoin's
next-day direction at close to chance level, both in 2019--2022 and in the untouched 2023--2026 period. The
comparison is still informative about the models. Low-variance learners (shrunken linear models, extra trees, large-$k$
neighbours, simple ensembles) are the most reliable. High-capacity learners overfit the training data and, through
tuning on noisy validation blocks, the model-selection step too. The conclusion holds across losses, kernels, encodings of
the calendar inputs and retraining frequencies, and with funding-rate, ETH, open-interest and change-point
features added. An expanding window helps modestly, and shorter horizons are clearly more
predictable. As with the equity-premium predictors of \citet{welch2008comprehensive}, instability over time does
more damage than any shortage of model flexibility. For a practitioner,
the advice is simple: start with a regularised linear model, average where you can, use all the history you have,
distrust validation-selected winners, and evaluate on a period you have never looked at. If there is an edge in
these features, it sits at horizons of hours, not days.

\clearpage
\bibliographystyle{plainnat}
\bibliography{references}

\clearpage
\appendix
\section{Feature definitions and search spaces}\label{app:features}
\begin{table}[h]
\centering\caption{Inputs. $P$: close; $r$: hourly log return; $M_w$: $w$-hour simple moving average of $P$;
$s_w(\cdot)$: $w$-hour sample standard deviation. Windows count hourly bars ending at $t$.}\label{tab:features}
\scriptsize\setlength{\tabcolsep}{4pt}
\begin{tabularx}{\textwidth}{@{}l>{\raggedright\arraybackslash}X l>{\raggedright\arraybackslash}X@{}}\toprule
Name & Definition & Name & Definition\\\midrule
\texttt{ret\_\{1,3\}h} & $P_t/P_{t-h}-1$ & \texttt{ret\_\{6,12,24,72,168\}h} & $\log(P_t/P_{t-h})$\\
\texttt{ma7\_25h} & $(M_7-M_{25})/P_t$ & \texttt{ma25\_99h} & $(M_{25}-M_{99})/P_t$\\
\texttt{ma7d\_25d} & $(M_{168}-M_{600})/P_t$ & \texttt{px\_vs\_30d} & $\log P_t-\log M_{720}$\\
\texttt{zscore\_24h} & $(P_t-M_{24})/s_{24}(P)$ & \texttt{accel\_3h} & $(P_t-P_{t-1})-(P_{t-3}-P_{t-4})$\\
\texttt{vol\_\{12,24,168\}h} & $s_w(r)$ & \texttt{vol\_ratio\_24\_168} & $\log(s_{24}(r)/s_{168}(r))$\\
\texttt{range\_24h} & $\log(\max_{24}\text{high}/\min_{24}\text{low})$ & \texttt{rsi\_14} & Wilder RSI, 14 bars\\
\texttt{eff\_24h} & $|P_t-P_{t-24}|/\sum_{24}|\Delta P|$ & \texttt{dd\_168h} & $\log P_t-\log\max_{168}P$\\
\texttt{skew\_72h} & sample skewness of $r$, 72 bars & \texttt{logvol\_z\_168} & 168h $z$-score of log quote volume\\
\texttt{trades\_z\_168} & 168h $z$-score of log trade count & \texttt{taker\_buy\_ratio\_24h} & 24h taker-buy volume share $-0.5$\\
\texttt{hour}, \texttt{dow} & hour of day (24), weekday (7); categorical & \texttt{price} (F9 only) & $P_t$, non-stationary\\
\multicolumn{4}{@{}p{\linewidth}@{}}{\emph{F9} = \texttt{price}, three MA spreads, \texttt{ret\_1h}, \texttt{ret\_3h}, \texttt{vol\_12h},
\texttt{zscore\_24h}, \texttt{accel\_3h} (the earlier version's set). \emph{F9S} replaces \texttt{price} by \texttt{px\_vs\_30d}.}\\
\multicolumn{4}{@{}p{\linewidth}@{}}{\emph{CP} = neural change score and four segment descriptors (cumulative return, volatility, duration, efficiency); Appendix~\ref{app:cp}.}\\
\bottomrule\end{tabularx}
\end{table}

\begin{table}[h]
\centering\caption{Search spaces (Optuna TPE, \nTrials{} trials per test block; log = log-uniform).}\label{tab:spaces}
\scriptsize\setlength{\tabcolsep}{4pt}
\begin{tabularx}{\textwidth}{@{}l>{\raggedright\arraybackslash}X@{}}\toprule
Model & Space\\\midrule
Ridge / lasso logit & $C\in[10^{-5},10]$ / $[10^{-4},10]$ log \\
Elastic net & $C\in[10^{-4},10]$ log, L1 ratio $\in[0.05,0.95]$\\
LDA / QDA & shrinkage $\in[10^{-4},1]$ log / covariance regularisation $\in[10^{-3},1]$ log\\
kNN & $k\in[5,1500]$ log, uniform or distance weights\\
Linear / RBF SVM & $C\in[10^{-5},1]$ / $C\in[10^{-2},30]$, $\gamma\in[10^{-4},1]$ log; Platt scaling on validation\\
Decision tree & depth $\in[1,20]$, min leaf $\in[1,2000]$ log\\
Random forest & 300 trees; depth $\in[2,20]$, min leaf $\in[1,1000]$ log, features per split $\in[0.05,1]$, row sample $\in[0.1,1]$\\
Extra trees & 300 trees; depth, min leaf, features per split as RF\\
XGBoost & learning rate $\in[0.005,0.3]$ log, depth $\in[1,8]$, min child weight $\in[1,500]$ log, row / column sample, $\lambda\in[10^{-3},100]$ log, $\gamma\in[10^{-4},5]$ log; early stopping (50)\\
LightGBM & learning rate, leaves $\in[2,128]$ log, min child samples $\in[5,1000]$ log, row / column sample, $\lambda$; early stopping\\
CatBoost & learning rate, depth $\in[1,8]$, $L_2\in[0.1,100]$ log, random strength $\in[0.1,10]$ log, row sample; early stopping\\
MLP (1/3/5 layers) & width $\in\{8,\dots,128\}$, dropout $\in[0,0.5]$, weight decay $\in[10^{-6},10^{-1}]$ log, lr $\in[10^{-4},10^{-2}]$ log; early stopping (patience 8)\\
GRU & width $\in\{8,16,32\}$, dropout, weight decay, lr; 48-hour input sequence; 8 trials\\
\bottomrule\end{tabularx}
\end{table}

\section{The neural change-point features}\label{app:cp}
The detector is the frozen network from the earlier version of this study. A two-hidden-layer MLP (65--32--32--1,
ReLU) reads a 32-hour window of simple returns, encoded as standardised returns $\tilde x$, $\log(1+\tilde x^2)$ and
the log window scale. It was trained with binary cross-entropy on 10{,}000 simulated windows with and without a break
in mean, variance or AR coefficient, under Gaussian, Student-$t$, contaminated and GARCH noise. It never saw market
data. Its synthetic test AUC is 0.61. The change score $d_t$ is its sigmoid output on the trailing window (N1). NR adds
four descriptors of the segment since the last alarm: cumulative log return, volatility, duration and efficiency.
An alarm fires when $d_t\ge0.8$, provided the score has fallen below 0.4 since the previous alarm and at least 10 bars
have passed.
Segments are capped at 120 bars, with a 20-bar fallback before the first alarm. We re-implemented the scoring and
segmentation from the archived code. On the original KuCoin series our features match the archived ones to within
$2\times10^{-7}$ for all 28{,}969 rows, which lets us score the same detector on the Binance series. The earlier
Gaussian-process variant (a Mat\'ern-3/2 stationary vs.\ change-point marginal-likelihood comparison, after
\citealt{wood2022slow}) was dropped after it fired only 1--10 alarms in 29{,}000 hourly fits.

\end{document}